\documentclass[sigconf,natbib=false,nonacm]{acmart}

\usepackage{tcolorbox}
\usepackage{float}
\newtcolorbox{definitionbox}{
  colback=gray!5,
  colframe=gray!40,
  boxrule=0.5pt,
  arc=2pt,
  left=4pt,
  right=4pt,
  top=4pt,
  bottom=4pt
}

\usepackage{amsthm}
\theoremstyle{definition}
\newtheorem{definition}{Definition}

\usepackage{xcolor}
\usepackage{listings}

\lstdefinelanguage{Turtle}{
  morekeywords={a,@prefix,@base},
  morecomment=[l]{\#},
  morestring=[b]"
}

\AtBeginDocument{
  }

\RequirePackage[
  datamodel=acmdatamodel,
  style=acmnumeric,
  ]{biblatex}

\begin{document}

\title{The Duty to Remember Memory: the DORY Unified SKOS Thesaurus of Memory Definitions}

\renewcommand{\shorttitle}{The Duty to Remember Memory}

\author{Krysto Dagues de La Hellerie}
\email{k.daguesdelahellerie@berger-levrault.com}
\orcid{0009-0002-3353-8213}
\affiliation{
  \institution{Berger-Levrault, Université Côte d'Azur, Inria, CNRS, I3S}
  \city{Sophia-Antipolis}
  \country{France}
}

\author{Mokhtar Boumedyen Billami}
\affiliation{
  \institution{Berger-Levrault}
  \city{Toulouse}
  \country{France}}
\email{mb.billami@berger-levrault.com}

\author{Catherine Faron}
\affiliation{
  \institution{Université Côte d'Azur, Inria, CNRS, I3S}
  \city{Sophia-Antipolis}
  \country{France}
\email{catherine.faron@inria.fr}
}

\author{Fabien Gandon}
\affiliation{
 \institution{Université Côte d'Azur, Inria, CNRS, I3S}
 \city{Sophia-Antipolis}
 \country{France}
\email{fabien.gandon@inria.fr}
 }

\author{Pierre Monnin}
\affiliation{
  \institution{Université Côte d'Azur, Inria, CNRS, I3S}
  \city{Sophia-Antipolis}
  \country{France}
\email{pierre.monnin@inria.fr}  
  }

\renewcommand{\shortauthors}{K. Dagues de La Hellerie et al.}

\begin{abstract}
Memory systems have been studied across multiple domains. Psychology and cognitive neurosciences studied human memory, knowledge management surveyed and designed corporate memories for decades, and artificial intelligence research developed many types of memories including the latest agentic memory architectures. 
As a result, the term ``memory'' and its derivatives are now used across many domains with different, sometimes incompatible meanings, which produces confusion and misalignment in the claims, methods and results. 
Recent memory frameworks for AI agents either draw definitions from other fields, or provide their own interpretation of what memory is, making it difficult to compare proposals.
This motivates our work on a unified thesaurus of the different forms of memory. In this paper, we bootstrap a SKOS thesaurus unifying definitions of the human, corporate and agentic memories grounded in a literature review. Such a thesaurus aims to serve as a reliable and reusable design tool to facilitate scientific communication and memory characterization of current and future memory systems.
\end{abstract}



\maketitle

\section{Introduction}
Memory is a fundamental mechanism across cognitive, organizational, and artificial systems, enabling the encoding, storage, consolidation, and retrieval of information from past experiences to influence behavior and decision-making \cite{stein1995organization,hu2025memory, wu2025human}. Despite this shared definition, memory research has evolved independently across three distinct domains: a) psychology and cognitive neuroscience studying human memory systems, b) organizational sciences and knowledge management examining corporate knowledge management, and c) artificial intelligence developing memory architectures for autonomous agents\footnote{In this paper, the term "agent" refers to LLM-driven agent system \cite{wu2025human}.}, expert systems, etc.

Organizational memories, unlike human ones, suppose that  someone decides what is stored, who can access it, and what can be modified, and how, which makes it one of the closest precedents for the memory systems now being built for AI agents.

Across these domains, several core memory categories recur, including short-term and long-term memory, working memory, explicit and implicit memory, as well as episodic and semantic memory~\cite{tulving1972episodic, squire1992declarative, stein1995organization, wu2025human}. However, this apparent overlap should not be mistaken for conceptual alignment. While these labels are reused across the three domains, they do not always designate the same kind of entity: in some cases they refer to cognitive functions, in others to organizationally externalized knowledge and procedures, and in others to computational mechanisms or implementation choices in AI systems~\cite{walsh1991organizational, stein1995organization, hu2025memory, wu2025human}.

We observe that these domains do not use entirely different vocabularies, but that they reuse a partially shared vocabulary with shifted meanings, scopes, and assumptions, which motivates the need for a unified conceptual framework.
This observation also holds when comparing frameworks within the same field. For instance, the confusion has become consequential with the 2024-2026 wave of LLM agentic memory architectures, where, e.g., Mem0~\cite{chhikara2025mem0} labels a vector store of conversations as ``long-term memory'', Zep~\cite{rasmussen2025zep} distinguishes episodic/semantic in a temporal knowledge graph, HippoRAG~\cite{jimenez2024hipporag} reinterprets ``long-term memory'' as hippocampal indexing over a KG whereas MemGPT~\cite{packer2023memgpt} drops the cognitive vocabulary entirely and recasts the problem as operating-system context paging.

Without a shared thesaurus, these architectural designs cannot be meaningfully compared.
\textbf{Therefore, we need to clarify and align the different concepts of memory and their definitions.}
To achieve this, we propose a SKOS thesaurus that can serve as a reliable reference to enable a more accurate characterization of the memory and capabilities of the systems. 
This thesaurus is formalized with Semantic Web standards so that it can be published, reused, and linked to existing vocabularies. It can be used to annotate memory architectures and memory components in a machine-readable way, supporting their integration and interoperability, as well as semantic search, question answering, and recommendation over agent memory designs.
This paper is structured as follows. Section~\ref{Memorydefs} defines memory within cognitive, organizational, and agentic AI contexts. Section~\ref{sec:Unified} presents our thesaurus of memory concepts unifying definitions across all three domains. Section~\ref{Temporal} examines the temporal dimension and its hierarchy of memory types, Section~\ref{Orthogonal} presents the orthogonal dimensions to this hierarchy. Section \ref{SKOS} presents the formalization of our thesaurus in SKOS, relying on semantic technologies to make it shareable and interoperable, and Section \ref{Use-case} introduces a use case.
Section~\ref{Conclusion} concludes with an outlook for future research and system design.

\section{Definitions of memory in cognitive sciences, corporate and agentic contexts}\label{Memorydefs}

We established definitions of the overall concept of memory from cognitive sciences, corporate memory, and agentic memory, a necessary step allowing us to consolidate them into a unified definition in Section~\ref{sec:Unified}. When it comes to human memory, we drew on the work of leading figures in the field, such as Baddeley, Tulving, and Squire. We did the same for organizational memory, drawing on the work of figures such as Stein, Walsh, and Ungson. For agentic memory, as we are currently witnessing an explosion of new memory frameworks in the literature, we began with analysing recent surveys~\cite{hu2025memory,wu2025human,zhang2025survey}. We also conducted a literature review using SciLex ~\cite{scilex2026},  allowing us to retrieve 400 publications from 2023 to 2026 indexed in Springer, OpenAlex, arXiv, DBLP, IEEE, HAL, and Semantic Scholar.

\subsection{Definition from cognitive sciences}\label{sec:sota}

\paragraph{State of the art and alternative views.}
Tulving~\cite{tulving1985many} defines memory as ``the capacity that permits organisms to
benefit from their past experiences''.
Zlotnik and Vansintjan~\cite{zlotnik2019memory} consider memory in a broader sense, based on the assumption that it can be stored outside the human brain, and defends the following definition: ``memory is the capacity to store and retrieve information''. To illustrate, a library could be an extension of knowledge in relation to human memory. The idea of externalizing the memory is not new and tools that serve as cognitive scaffolding have been a recurrent concern for centuries with, more recently, the Memex of Bush in 1945~\cite{bush1945we}, the hypertext of Nelson in 1965~\cite{nelson1965complex} and the Web of Berners-Lee~\cite{berners1989information} in 1989. In 2001, Clark~\cite{clark2001natural} defended the idea that the human mind naturally extends beyond the biological brain to encompass the tools and technologies with which it interacts. And in 2013, Monnin and Halpin~\cite{monnin2013toward} asked the open question of whether the Web should be considered as part of an extended mind.

This kind of considerations open a debate about whether some mechanisms or systems should be considered as extensions of memory and finds echoes in systems from agentic memory or organizational memory, where, \textit{e.g.}, a Retrieval Augmented Generation (RAG) system~\cite{DBLP:conf/nips/LewisPPPKGKLYR020} could be considered as an extension of a LLM's memory.
Yet, in multiple works, memory is primarily defined as the brain's inner ability to store, retain, and recall information, allowing us to preserve past experiences, skills, and knowledge~\cite{wu2025human, squire2009memory}.

\paragraph{Our position.}
We adopt this last definition: 
\begin{definitionbox}
\begin{definition}[Human memory]\label{def:human-memory}
The brain's ability to store, retain, and recall information, allowing us to preserve past experiences, skills, and knowledge.

\end{definition}
\end{definitionbox}

This definition comes from the main memory processes, although other processes such as encoding, reflection, forgetting also exist. Its main characteristic lies in defining memory as a mechanism, not as a simple collection of information.

\subsection{Definition of a corporate memory}

\paragraph{State of the art and alternative views.}

Corporate memories, also called organizational memories, also have multiple definitions.
For Walsh and Ungson~\cite{walsh1991organizational}, an organizational memory refers to stored information from an organization's history that can be brought to bear on present decisions,
a view similarly adopted by Stein~\cite{stein1995organization}. 
Dieng et al.~\cite{dieng2001methodes} aggregate different notions of corporate memory and define it as ``a persistent, explicit, disembodied representation of knowledge and information within an organization, in order to facilitate access, sharing, and reuse by the appropriate members of the organization in the context of their tasks''.

However, these definitions are not based on memory processes. The view that organizational memory is merely a collection of stored information is a matter of debate. For example, in their paper, Bannon and Kuutti~\cite{bannon1996shifting} criticize the view of organizational memory as a metaphor for storage and advocate for a more active conception of remembering.
Yet, the processes of organizational memory are well defined. Stein~\cite{stein1995organization}, for example, identifies as processes knowledge acquisition, retention, maintenance and retrieval, where some processes are common to the definitions of agentic and human memory.

\paragraph{Our position.}
As for other definitions of memory, we consider a corporate memory as a mechanism. Therefore we propose to aggregate Dieng et al.'s definition with the main processes of memory:

\begin{definitionbox}
\begin{definition}[Corporate memory]\label{def:Corporate-memory}
A system capable of acquiring, retaining, maintaining, and retrieving persistent representations of an organization's knowledge, in order to facilitate its access, sharing, and reuse by the appropriate members in the context of their tasks.
\textit{syn.} Organizational memory~\cite{walsh1991organizational}.
\end{definition}
\end{definitionbox}

\subsection{Definition of agentic memory}
\paragraph{State of the art and alternative views.}

Recent works that aim to compare human memory with agentic memory mechanisms define LLM-driven memory mechanisms as the process of acquiring, storing, retaining, and subsequently retrieving information~\cite{wu2025human}. 
Hu et al.~\cite{hu2025memory} defines memory as a persistent, self-evolving system that allows an agent to maintain its consistency and adaptability over time.
Zhang et al.~\cite{zhang2025survey} identifies three phases in the agent-environment interaction process:
(1) memory writing, that transforms raw observations into the actually stored
memory contents, (2) memory management,  which combines reflection, merging, and forgetting information, and (3) memory reading, to obtain important information from the memory to support the next agent action, corresponding to retrieval.
These processes are analogous to the encoding, retention, maintenance, and retrieval processes defined in other domains.

\paragraph{Our position.}
Similarly to human memory, agentic memory is also defined as a mechanism through its main processes, hence leading to the following definition:
\hfill
\begin{definitionbox}
\begin{definition}[Agentic memory]\label{def:agentic-memory}
The process, for an agent, of acquiring, storing, retaining, and subsequently retrieving information.
\end{definition}
\end{definitionbox}

\section{Unified definition of memory and main dimensions of its taxonomy}\label{sec:Unified}

Through our research on memory, we can identify four main processes that are common to all fields :
\begin{description}
\item[Acquisition], or encoding, is the process of transforming a received signal into a memory trace 
\item[Retention], is the process of keeping acquired information available over time, ranging from a brief instant to indefinite persistence. It includes consolidation, the process of stabilizing information into a persistent form, i.e. the transition from short-term to long-term memory.\
\item[Maintenance]~refers to the process of modifying or deleting stored information. This process encompasses other sub-processes, such as forgetting or reconsolidation. In our view, this process also includes the sub-process of abstraction, which involves generalization and decontextualization to create abstract information from concrete instances. Abstract memory and the abstraction process are defined and used in multiple works~\cite{stein1995organization, stein1995actualizing, lehner2000can, wang2024agent, yang2026plugmem, zhao2024expel, barsalou1999perceptual, yee2019abstraction}.
\item[Retrieval]~refers to the process of accessing specific stored information.
\end{description}

Now that we have consolidated the definitions of memory in the three foundational fields according to the involved processes, we can unify them in one unique definition based on the main processes identified: acquisition, retention, maintenance and retrieval.

\begin{definitionbox}
\begin{definition}[Memory]\label{def:memory}
A mechanism able to acquire, store, retain, manage and retrieve information.
\end{definition}
\end{definitionbox}

In specific domains, there exist previous works to define and organize the sub-concepts of memory.
In cognitive science for example, we find the well-known taxonomy of Squire~\cite{squire2004memory} focused on long-term memory. In corporate memories and knowledge management, we find related studies such as ones proposed by Stein~\cite{stein1995organization} or the models of commonKADS~\cite{schreiber2000knowledge}.
In the field of AI agent, multiple works propose their own taxonomy 
often analogously to human memory~\cite{wu2025human,hu2025memory,sumers2023cognitive}.
However, in this paper, we propose a unified taxonomy that captures an overview of the multiple concepts of memory across multiple domains. This taxonomy allows us to better categorize memory framework proposals, understand what has already been implemented or is not considered yet, and thus guide future work to incorporate sub-concepts of memory that have received little attention to date.

\begin{figure}[H]
  \centering
  \includegraphics[width=0.45\textwidth]{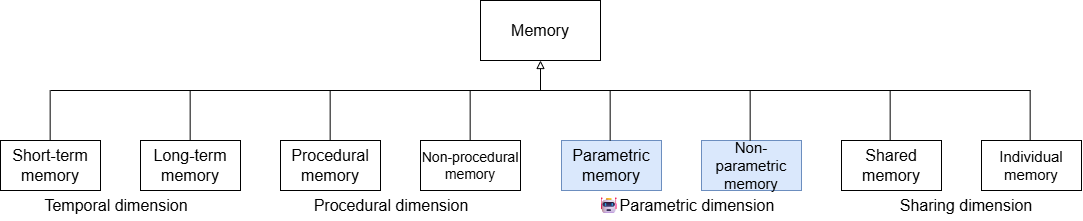} 
  \caption{Different dimensions of memory. The parametric dimension is specific to agentic memory.
  }
  \label{Dimensions}
\end{figure}

We can divide memory into several dimensions (Figure~\ref{Dimensions}).
The temporal dimension has been the focus of the most research. It defines long-term and short-term memory, as well as their subcategories organized into a hierarchy (Figure~\ref{Hierarchy}). The other dimensions concern types of memory that cannot be merged directly into the same hierarchy, such as procedural (Section~\ref{Procedural}) or parametric memory (Section~\ref{parametric}).

\section{Temporal dimension: long-term and short-term memory}\label{Temporal}
\begin{figure}[H]
  \centering
  \includegraphics[width=0.45\textwidth]{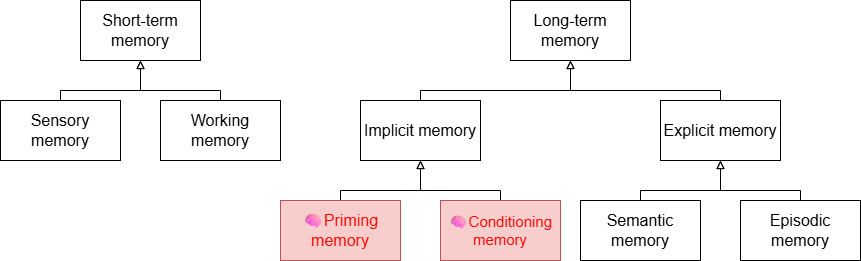} 
  \caption{Hierarchy of memory types for the temporal dimension. Priming memory and conditioning memory are specific to human cognition.}
  \label{Hierarchy}
\end{figure}

The concept of memory is often split in two different types: long-term and short-term memory.
However, multiple works came to the conclusion that this classification alone is not sufficient~\cite{hu2025memory}. Our study of the current state of the art led us to identify a hierarchy of memory subcategories for the temporal dimension (Figure~\ref{Hierarchy}).

\subsection{Short-term memory} 

\paragraph{State of the art and alternative views.}
For humans, \textit{short-term memory} refers to the information we temporarily store and process~\cite{wu2025human}, also often referred to as a \textit{working memory}.
But a defensible proposition is that \textit{short-term memory} encapsulates both \textit{sensory memory} and \textit{working memory} as they both manipulate temporary information~\cite{atkinson1968human, budson2023we}.
In organizational contexts, short-term memory carries a relative meaning: ``information maintained for just a few hours would be considered short term to members of most organizations, but not to a trader executing buy and sell decisions''~\cite{stein1995organization}. The temporal dimension then differs in function of the organizational environment and the tasks.

In agentic systems, short-term memory manifests mainly in the active context window during a conversational episode~\cite{wu2025human}. 
It is also described as an in-trial memory, as it is used only for a given task in comparison with long-term memory which is cross-trial \cite{hu2025memory, zhang2025survey}. However, this description is also used for working memory~\cite{hu2025hiagent}.

\paragraph{Our position.} Across our studies, we identified that the different definitions of short-term memory have one thing in common: they all concern information that is temporary. Therefore, we also consider a valid synonym could be \textit{temporary memory}. It also can be divided in two sub-concepts, \textit{sensory memory} and \textit{working memory}. We propose the following definition: 

\begin{definitionbox}
\begin{definition}[Short-term memory]\label{def:short-term-memory}
a memory where information is maintained for a limited period of time, often for the duration of a specific task. 
\textit{syn.} temporary memory, in-trial memory~\cite{hu2025memory}.
\end{definition}
\end{definitionbox}

\textit{Short-term memory} can be divided into \textit{sensory memory} and \textit{working memory} as detailed next.

\subsubsection{Sensory memory} 
\paragraph{State of the art and alternative views.}
\textit{Sensory memory} constitutes the briefest form of memory, storing momentary sensory information acquired from the external world before further cognitive processing happens~\cite{budson2023we}. For humans, \textit{sensory memory} encompasses modality-specific information: iconic memory for visual information, echoic memory for auditory input, and haptic memory for tactile sensations. It typically lasts only a few milliseconds to a few seconds~\cite{wu2025human}.
Budson and Kensinger \cite{budson2023we} provide some examples, like a view of a sunset or the sound of a bird chirping. These constitute the initial stage of perception, with only a small fraction selected for further processing based on attention and relevance.
In organizational contexts, \textit{sensory memory} has limited direct application, as organizations do not possess sensory organs. However, initial data acquisition could be conceptualized as analogous to sensory buffers that briefly hold raw data before filtering and consolidation into organizational memory.
For agentic systems, sensory memory corresponds to the initial conversion of inputs (text, images, speech, video) into machine-processable signals. When an LLM-based agent perceives external information, this raw data undergoes tokenization, embedding, and initial encoding before higher-order processing. This is analogous to human sensory memory, serving as a brief holding buffer before the information enters working memory or is discarded~\cite{wu2025human}.

\paragraph{Our position.} The key cross-domain characteristics of sensory memory are modality-specific encoding and an extremely brief retention, allowing us to define sensory memory as follows:

\begin{definitionbox}
\begin{definition}[Sensory memory]\label{def:sensory-memory}
Temporary storage of raw information that has just been acquired and has a very brief duration before disappearance.

\end{definition}
\end{definitionbox}

\subsubsection{Working memory}

\paragraph{State of the art and alternative views.} Working memory represents a capacity-limited mechanism that allows active maintenance of information ``in mind'' and its manipulation to support higher-order cognition~\cite{budson2023we, hu2025memory}. Working memory involves active selection, maintenance, and transformation of task-relevant information.
Baddeley and Hitch first described it as ``a limited capacity `work space' which can be divided between storage and control processing demands''~\cite{baddeley2020working}.
In cognitive science, working memory supports complex activities such as mental arithmetic, following multi-step instructions, and maintaining conversation context. Budson and Kensinger~\cite{budson2023we} give some examples, like repeating in our mind a number while finding a phone before dialing or calculating the tip in a restaurant.
In the context of organizational knowledge, working memory could be compared to a collaborative workspace, where temporary shared information is processed
\cite{schmidt1992taking}: ``Cooperative work is not facilitated simply by the provision of a shared database, but requires the active construction by the participants of a common information space where the meanings of the shared objects are debated and resolved, at least locally and temporarily''.

For agentic systems, working memory has become increasingly important. In~\cite{hu2025memory}, it is defined as ``the set of mechanisms for the active management and manipulation of context within a single episode (...) to transform the context window from a passive buffer into a controllable, updatable, and interference-resistant workspace''. In~\cite{hu2025hiagent}, it is described as ``the essential historical information required by the LLM at a given moment \textit{t} to complete the current task''.  
It is also dubbed \textit{in-trial memory}, as it concern only the current task, but this term is also assigned to \textit{short-term memory} in other works~\cite{hu2025memory}.

\paragraph{Our position.}

Working memory's key properties distinguish it from both sensory memory (because it has longer duration and active manipulation) and long-term memory (because it is temporary, capacity-limited and task-specific). In the state of the art's definitions, it actively serves as a cognitive workspace for reasoning, problem-solving, and decision-making motivating the following definition.

\begin{definitionbox}
\begin{definition}[Working memory]\label{def:working-memory}
A mechanism for actively selecting, maintaining, modifying and handling information for a current task. 
\end{definition}
\end{definitionbox}

\subsection{Long-term memory}
\paragraph{State of the art and alternative views.}
 \textit{Long-term memory} refers to information stored durably through consolidation processes that strengthen and stabilize memory traces, resisting forgetting~\cite{wu2025human}.
Memory consolidation, or retention \cite{stein1995organization}, is described as the transformation of short-term memory into long-term memory \cite{wu2025human, hu2025memory}. Therefore, a synonym could be \textit{consolidated memory}.

In the field of agentic memory, it can be referred to as \textit{cross-trial memory}, as it persists through the execution of different tasks~\cite{hu2025memory, zhang2025survey}. 
An interesting distinction between long-term memory and short-term memory for AI agents can be made based on interaction granularity (cross-trial vs. in-trial), whereas in cognitive science and knowledge management, it is based on retention time. This temporal dimension is universal across all three memory domains, even if the specific mechanisms and timescales differ. Human memory consolidation occurs through synaptic plasticity and the gradual transfer and reorganization of memories from
the hippocampus to the neocortex~\cite{wu2025human}.  Organizational retention happens through different means and mechanisms such as communication means, databases, procedures~\cite{stein1995organization}. Agentic consolidation merges new memories with already existing ones, ensuring that learning is cumulative~\cite{hu2025memory}.

\paragraph{Our position.}
The common feature of long-term memory found in the state of the art is its persistence, whether over time or across tasks leading us to the following definition:

\begin{definitionbox}
\begin{definition}[Long-term memory]\label{def:long-term-memory}
Memory concerning informations durably kept through consolidation processes that strengthen and stabilize memory traces, resisting forgetting.
\textit{syn.} consolidated memory, cross-trial memory~\cite{hu2025memory}.
\end{definition}
\end{definitionbox}

Long-term memory can be divided into \textit{explicit memory} and \textit{implicit memory}, also respectively referred to as \textit{declarative memory} and \textit{non-declarative memory}.

The distinction between \textit{explicit memory} and \textit{implicit memory} has been made in cognitive science~\cite{budson2023we, squire1992declarative}, organizational memory studies~\cite{stein1995organization, dieng2001methodes}, and in agentic memory research~\cite{wu2025human, hu2025memory} and we detail it in the next sections.

\subsubsection{Implicit memory}

\paragraph{State of the art and alternative views.}

\textit{Implicit memory}, or \textit{non-declarative memory}, represents information that is difficult to describe, such as ``how to ride a bike''.

In the field of corporate memory, implicit memory corresponds to tacit knowledge: ``Tacit knowledge comprises, on the one hand, a cognitive component, namely the mental models that humans form about the world (...) and, on the other hand, a technical component, namely concrete know-how, skills that can be applied in specific contexts'' (translated from \cite{dieng2001methodes}).
For Hu et al.~\cite{hu2025memory}, it is ``the mechanism by which agents encode historical trajectories, distilled strategies, and interaction outcomes into durable, retrievable representations (...) This paradigm parallels human non-declarative memory''.

Note that, in the field of human memory, implicit memory is divided into categories like priming memory, classical conditioning memory, and \textit{procedural memory}~\cite{budson2023we, squire2004memory}. This latest subcategory is the only one also defined in other fields. Alternatively, some recent works compare \textit{procedural memory} with \textit{explicit memory}~\cite{sumers2023cognitive}. Due to these various views, we choose to include procedural memory in the hierarchy as a non disjoint category attached to the root (see Section~\ref{Procedural}).

\paragraph{Our position.}  
\textit{Implicit memory} is a high-level representation, and our view does not really differ from the state of the art, so we adopt the following definition:

\begin{definitionbox}
\begin{definition}[Implicit memory]\label{def:implicit-memory}
Memory related to informations that are difficult to verbalize, related to skill and know-how.
\textit{syn.} non-declarative memory~\cite{squire1992declarative}, tacit memory~\cite{nonaka1994dynamic}.
\end{definition}
\end{definitionbox}

\subsubsection{Explicit memory}

\paragraph{State of the art and alternative views.}
\textit{Explicit memory}, often referred to as \textit{declarative memory}, represents information that can be easily accessed and described in words~\cite{wu2025human, budson2023we}.
Squire~\cite{squire1992declarative} describes it as ``the kind of memory that is usually meant when the terms `memory' and `remembering' are used in ordinary language''. He also makes the affirmation that it provides a ``recollections of facts
and events''. 
In terms of knowledge management, it consists of explicit knowledge, using symbolic representations and captured in libraries, archives, databases and knowledge bases~\cite{dieng2001methodes}. It differs from \textit{tacit memory} and \textit{procedural memory}~\cite{stein1995organization}.

\paragraph{Our position.} Our view does not differ from the state of the art described above, given that explicit memory is a high-level representation of memory. Therefore we adopt the consensus definition.

\begin{definitionbox}
\begin{definition}[Explicit memory]\label{def:explicit-memory}
Memory related to information that can be easily accessed and described in symbolic languages such as natural language.
\textit{syn.} Declarative memory~\cite{squire1992declarative}.
\end{definition}
\end{definitionbox}

\textit{Explicit memory} includes two other memory types: \textit{semantic memory} and \textit{episodic memory} whose first distinction is from Tulving~\cite{tulving1972episodic}. \\ \\ \\

\subsubsection{Semantic memory} 

\paragraph{State of the art and alternative views.}
\textit{Semantic memory} refers to memories relating to facts, knowledge, and concepts that are independent of a particular spatio-temporal context i.e., de\--con\-text\-ualized knowledge (scientific knowledge, rules, general principles).

For humans, it is related to facts and knowledge~\cite{wu2025human}, such as ``the color of a tiger's stripes, the purpose of a fork, and new vocabulary words in Arabic language class''~\cite{budson2023we}.

Tulving describes it as ``a mental thesaurus, organized knowledge a person possesses about words and other verbal symbols, their meaning and referents, about relations among them, and about rules, formulas, and algorithms for the manipulation of these symbols, concepts, and relations'' \cite{tulving1972episodic}.
In an organizational context, it can be related to techno-scientific knowledge, policies, values, ethics and strategies~\cite{stein1995organization}.
It also includes ontologies and thesauri~\cite{abecker1998toward}.
Wu et al.~\cite{wu2025human} describe factual knowledge and learned information for agentic memory as analogous to \textit{semantic memory}. However, they claim that \textit{semantic memory} in LLM-driven memory mechanisms is necessarily parametric, a point we discuss in Section~\ref{parametric}.

\paragraph{Our position.} Since the definitions and examples in the three fields are fairly clear and similar, we can define semantic memory as follows: 

\begin{definitionbox}
\begin{definition}[Semantic memory]\label{def:semantic-memory}
Memory related to facts, knowledge, and concepts that are independent of a particular spatio-temporal context i.e., de-contextualized knowledge (scientific knowledge, rules, general principles).
\end{definition}
\end{definitionbox}

\subsubsection{Episodic memory} 

\paragraph{State of the art and alternative views.}
Episodic memory refers to memories related to experiences and events that occurred in a specific spatio-temporal context i.e., unique and localized occurrences.
For human memory, it represents a given episode in our life such as what we had for dinner yesterday or how we celebrated our last birthday~\cite{budson2023we}. It consists of personally experienced events associated with specific temporal and spatial contexts: the \textit{what}, \textit{where}, and the \textit{when} of an episode~\cite{squire2004memory}.
Tulving describes it as a system that ``receives and stores information about temporally dated episodes or events, and temporal-spatial relations among these events''~\cite{tulving1972episodic}.
In the context of corporate memory, it corresponds to concrete and descriptive knowledge, observable and tangible facts of past organizational activity, encompassing events, people, inputs, and outputs~\cite{stein1995organization}.

For agentic memory, it refers to  user-specific information and interactions~\cite{wu2025human}.

\paragraph{Our position.} As with \textit{semantic memory}, \textit{episodic memory} has a clear definition in each field. We can therefore define it as: 

\begin{definitionbox}
\begin{definition}[Episodic memory]\label{def:episodic-memory}
Memory related to experiences and events that occurred in a specific space-time context, i.e. unique and localized occurrences.
\end{definition}
\end{definitionbox}

\section{Orthogonal dimensions}\label{Orthogonal}

\subsection{Procedural dimension}\label{Procedural}

\paragraph{State of the art and alternative views.}
In cognitive science, \textit{procedural memory} was initially described with a definition that is now used for non-declarative memory. The concept has since evolved to be considered a part of \textit{implicit memory}~\cite{squire1992declarative, budson2023we}. Therefore, \textit{procedural memory} encapsulates skill-based knowledge, what we learn by doing, such as remembering how to ride a bike. In this field it is also called \textit{muscle memory}.

In the fields of knowledge management and agentic memory, there are generally no other subcategories of implicit memory, such as priming and conditioning memory. This is the reason that some works divide directly long-term memory into declarative and procedural memory \cite{sumers2023cognitive}. However, there are some definitions of procedural memory that differ from cognitive science, saying that it can be explicit (e.g. a procedure, a workflow) or implicit (procedures induced by model weights)~\cite{sumers2023cognitive}.

\paragraph{Our position.} In order to be consistent with the different areas in which memory is represented, we cannot simply adopt the cognitive science's vision about procedural memory and claim that it is part of implicit memory. As mentioned above, procedural memory can be represented explicitly, \textit{e.g.}, in LLM prompts, agent code, and even in procedural manuals for businesses.
We can also mention externalization, \textit{i.e.} the transition from tacit to explicit information for the purpose of learning, by referring to Nonaka's SECI model~\cite{nonaka1994dynamic}. Since procedural memory can be either implicit or explicit, we conclude that it is attached to the root of our hierarchy as a non disjoint category. 

\begin{definitionbox}
\begin{definition}[Procedural memory]\label{def:procedural-memory}
Memory concerning habits, skills, procedures or instructions related to how to perform a task, whose content is held implicitly or explicitly.
\end{definition}
\end{definitionbox}

\subsection{Parametric memory} \label{parametric}
\paragraph{State of the art and alternative views.}
In multiple works, \textit{parametric memory} is defined as information contained in the model's parameters~\cite{hu2025memory, wu2025human, zhang2025survey}.
It is described as something that implicitly influences the agent’s actions~\cite{zhang2025survey}.
However, they are not consistent with their analogy with human memory.
Some systems define their parametric memory as a \textit{semantic memory} for LLM, which is debatable since external database like knowledge graphs can also provide some semantic information. 
Others define  knowledge stored in the LLM weights as part of a \textit{procedural memory}~\cite{sumers2023cognitive}.
We must also discuss whether KV cache should be considered part of parametric memory or not. Wu, for example, describes KV cache as a form of short-term parametric memory, making the assumption that parametric memory can either be part of semantic memory, or short-term working memory~\cite{wu2025human}. Hu et al.~\cite{hu2025memory}, on the other hand, places KV cache in a new category called \textit{latent memory}, which represent information stored in the model's internal hidden states, continuous representations, or evolving latent structures.

\paragraph{Our position.}
Parametric memory is commonly described as a memory about information stored in the model parameters. However, models also retain information through other internal representations, e.g., KV cache or internal hidden states, which likewise contribute to memory.
The definitions above also disagree  on the cognitive role of parametric memory : some treat parametric memory as a form of semantic memory, whereas others associate it with procedural or short-term memory, depending on the model architecture and training paradigm.
Rather than adopting one interpretation over another, we decouple the storage mechanism from the memory function. We therefore treat parametric memory as a separate dimension that characterizes how information is represented internally, independently of its cognitive role. This abstraction accommodates different implementations, allowing, for example, parametric long-term memory, parametric procedural memory, and their non-parametric counterparts.

\begin{definitionbox}
\begin{definition}[Parametric memory]\label{def:parametric-memory}
A form of memory for AI agents where information is encoded directly into the model's internal representations, e.g., parameters, states, KV cache.
\end{definition}
\end{definitionbox}

\subsection{Shared memory}
\paragraph{State of the art and alternative views.}

The notion of shared memory is theorized across multiple fields. In team psychology, the central concept is the shared mental model, defined as ``knowledge structures held by members of a team that enable them to form accurate explanations and expectations for the task, and in turn, to coordinate their actions and adapt their behavior to demands of the task and other team members''~\cite{cannon2001reflections}. This cognitive convergence, where members hold compatible, overlapping representations of the task and team, enables implicit coordination without the need for explicit communication. We can note that shared mental models constitute a form of \textit{implicit shared memory}, as knowledge is distributed and incorporated through interaction rather than stored in an externally accessible knowledge base. In organizational memory, Walsh and Ungson~\cite{walsh1991organizational} argue that retention extends to a supraindividual collectivity through a process of sharing: ``the thread of coherence that characterizes organizational interpretations is made possible by the sharing of interpretations, [such that] the organizational interpretation system in part transcends the individual level.'' This shared substrate is encoded in common culture, institutionalized routines, and collective interpretive schemes that ensure all members operate from a consistent representational baseline. As for an explicit representation of \textit{shared memory} it takes the form of externalized and accessible informations such as shared documents or databases, that multiple members can directly consult or update. In agentic AI systems, shared memory refers to a centralized architecture in which a common knowledge pool is accessible by all agents simultaneously, enabling collective consistency and knowledge reuse across the system. This paradigm's importance is increasingly recognized as memory systems evolve from exclusive, agent-specific stores toward interconnected, collaborative architectures~\cite{zhang2025survey,wu2025human}. For example, MemOS~\cite{li2025memos} illustrates this trend by segmenting memory into private, shared, and global layers and providing a mechanism where memory can be shared across multiple agents. 

\paragraph{Our position.}
These fields converge toward a common definition, which we adopt here. 

\begin{definitionbox}
\begin{definition}[Shared memory]\label{def:abstraction}
Memory system in which members have access to shared and centralized information, enabling collective consistency.
\end{definition}
\end{definitionbox}

\section{SKOS Formalization} \label{SKOS}

In order for our taxonomy to be used as a reference framework and support analysis and design in scientific communication, (semi-automated) literature review, and interoperability, it has to be shareable, referenceable, machine-readable, and extensible. Semantic technologies are well suited to meet these requirements. Following Semantic Web and Linked Data practices, we therefore formalized it as a SKOS (Simple Knowledge Organization System) thesaurus.
Our thesaurus, nammed DORY (Duty Of Remembering memorY) is published under the namespace \url{http://anonymous/dory/voc/}\footnote{Anonymized URI for review. The real URI will be released upon acceptance.} with content negotiation. Each memory concept has a persistent URI derived from this base (e.g.
\url{http://anonymous/dory/voc/WorkingMemory}), so that any resource can be cited and linked from external datasets and tools.
Every entry of our taxonomy is modeled as a \texttt{skos:Concept} and belongs to the \texttt{skos:ConceptScheme} \texttt{dory:MemoryTaxonomy} gathering all the concepts of memory and whose unique top concept represents the unified notion of \textit{Memory} defined in the previous section. The consolidated definitions produced in this work are attached directly to their concepts through the property \texttt{skos:definition}. 

Figure \ref{fig:short-term} shows an example description of a concept in DORY.

As already explained, the central challenge motivating our work is that cognitive sciences, knowledge management, and agentic AI use partially overlapping terminologies while assigning different meanings and scopes to the same terms. Rather than addressing this issue by creating a separate concept for each discipline-specific usage of a term, DORY adopts an evidence-based stance: each type of memory is represented by a single unified concept, while the way in which each discipline defines it is captured  by linking the scientific literature to the labels associated to that concept through quotes. 
Technically, formalization relies on the SKOS-XL extension in which labels are reified as \texttt{skosxl:Label} resources (e.g., line 9 on Figure \ref{fig:short-term}). Each label is then supported by one or more \texttt{bibo:Quote} resources (e.g. line 16 on Figure \ref{fig:short-term}) connected via the property  \texttt{dct:source}, that preserve the exact wording of the definition found in the source together with its bibliographic reference. Each quote is also related to the core memory concept of the discipline from which it originates through the property \texttt{dct:subject} (line 17 Figure \ref{fig:short-term}). 
For a given DORY concept, this modeling choice makes it possible to observe how cognitive science, knowledge management, and agentic AI works each phrase the concept, as well as where their terminology converge or diverge, based on traceable evidence from the literature. 
As a result, DORY contains a total of 19 concepts, 25 labels, drawn from 19 articles from which we extracted 67 quotes. 

\begin{figure}[h]
\begin{lstlisting}[language=Turtle, xleftmargin=1.8em]
dory:ShortTermMemory a skos:Concept ;
    skos:broader dory:Memory ;
    skosxl:prefLabel dory:ShortTermMemoryLabel;
    skosxl:altLabel dory:ShortTermMemoryAltLabel ;
    skos:definition "A memory where information is maintained for a limited period of time, often for the duration of a specific task."@en ;
    skos:narrower dory:WorkingMemory;
    skos:narrower dory:SensoryMemory .

dory:ShortTermMemoryLabel a skosxl:Label ;
    skosxl:literalForm "Short-Term Memory"@en, "Mémoire à court terme"@fr ;
    dct:source dory:WuQuote2 ;
    dct:source dory:HuQuote3;
    dct:source dory:HuQuote4;
    dct:source dory:SteinQuote2.

dory:WuQuote2 a bibo:Quote ;
    dct:subject dory:HumanMemory ;
    dct:isPartOf <https://doi.org/10.48550/arXiv.2504.15965> ;
    rdf:value "Short-term memory refers to the information we temporarily store and process, typically lasting from a few seconds to a few minutes, and includes sensory memory and working memory" .
\end{lstlisting}
    \caption{Excerpt of the formalization of the short-term memory concept in DORY.}
    \label{fig:short-term}
\end{figure}

\section{Usage and use case} \label{Use-case}

Our proposed thesaurus supports aligning application requirements for targeted use cases with the characteristics of memory systems, enabling practitioners to navigate the growing landscape of agentic memory systems and identify the most suitable solutions. Used in this way, the thesaurus serves as a reference for recommending memory systems that match the memory types required by a given application.

To illustrate, we recently used the DORY thesaurus in a use case about a knowledge graph-based memory system for industrial maintenance.
The system needs to aggregate heterogeneous data such as intervention reports and technical documentation in order to gain insights and respond to a question expressed in natural language by a technician.
In this case, multiple memory types are involved: episodic memory for intervention reports that are dated, semantic memory for technical documentation. Procedural memory is envisaged for workflows extracted from both sources by reconstructing the ordered sequences of actions that led from a symptom to a resolution, whether these sequences are prescribed by the documentation or evidenced by repeated interventions. Finally, the information retained throughout the interaction with the technician—the equipment in question, the hypotheses already ruled out, and the constraints identified along the way—are part of the working memory, and are transient and erased once the intervention is complete.
Even if they are based on the same data structure that is the knowledge graph, each of these types of memory is fed by a different source, requires a distinct processing pipeline, and the information is subject to different update and invalidation mechanisms.
Without a thesaurus,  identifying adequate memory systems for these requirements is challenging: memory frameworks that support different types of memory cannot be meaningfully compared, let alone combined. For example Zep~\cite{rasmussen2025zep} with an episodic and semantic memory using a temporal graph cannot be meaningfully compared with AgentWorkflow Memory~\cite{wang2024agent} which learns reusable workflows.

More generally, by addressing this kind of ambiguity, our thesaurus contributes to the emergence of a common language for memory, supporting both scientific analysis and the design of future memory systems. In particular, it helps address ambiguity in memory-related descriptions, thereby allowing researchers to structure literature surveys, classify contributions according to the memory types they rely on, compare memory architectures across disciplines, and develop new memory frameworks that target under-explored memory sub-concepts.

\section{Conclusion, perspective and future works}\label{Conclusion}

In this paper, we presented a SKOS thesaurus designed to provide a reference when characterizing a memory and its processes or the requirements of considered use cases, easing alignment between requirements and systems to adopt. 
We hope that our work will contribute to the emergence of a common language on memory, capable of supporting both scientific analysis and the design of future systems.
We intend to use this thesaurus as part of a semantic data modeling project focused on industrial maintenance, which will support an AI agent system that implements various types of memory, as described in Section \ref{Use-case}. In this setting, its concepts will serve to semantically annotate the contents of each memory, so that the system can retrieve and exploit them according to their type. We believe that a knowledge graph relying on the thesaurus concepts to associate each piece of maintenance data with the corresponding memory type will help categorize the system's memory pipelines, so that each type of information is processed in the most adequate manner.

\begin{acks}
This work was supported by the French government through the France 2030 investment plan managed by the National Research Agency (ANR), as part of the Initiative of Excellence Université Côte d’Azur (\href{https://anr.fr/ProjetIA-15-IDEX-0001}{ANR-15-IDEX-0001}), and by the 3IA Côte d’Azur (ANR-23-IACL-0001).
\end{acks}

\printbibliography

\appendix

\end{document}